%% file: JPEGAI_TSC_Clipping_True.tex
\documentclass{article}
\usepackage{spconf}
\usepackage{amsmath,amssymb,booktabs,tikz}
\usetikzlibrary{arrows.meta,positioning}
\usepackage{algorithm}%
\usepackage{algorithmic}%
\usepackage{lmodern}
\usepackage{url}
\input{math_commands.tex}

\title{Towards Green JPEG AI Decoding via Dual-Stage Mixed-Norm Clipping }
\name{Michel Barlaud, Life Fellow IEEE}
\address{Laboratoire I3S, UCA CNRS Sophia Antipolis France}
\date{November 2026}

\begin{document}
\maketitle

\begin{abstract}
We propose a dual-stage variational framework for
structured sparsification of pretrained JPEG AI
decoders, without retraining or modifying the
encoded bitstream.

Both stages are formulated as convex optimization
problems minimizing the Frobenius distance under
column-wise $\ell_\infty$ constraints, with adaptive
thresholds determined by Euclidean projection onto
the $\ell_1$ ball.

The first stage introduces Factorized Radial
Mixed-Norm Clipping (F-MNC), which incorporates
radial constraints to preserve the rank-one
structure of the query--key contributions.
Its closed-form solution admits an exact factorized
implementation, reducing the clipping complexity
from $O(c^2n)$ to $O(cn)$ when using a linear-time
$\ell_1$ projection.
A mixed-norm-preserving rescaling is introduced
with a uniformly bounded Frobenius approximation
error.

The second stage induces structured column
sparsity in the attention matrix through
closed-form element-wise clipping.
Both stages enable compact dense matrix
multiplications without specialized sparse
operators.

Experiments on Kodak demonstrate structured
attention MACC reductions ranging from
$36.21\%$ to $48.18\%$ across the five pretrained
JPEG AI operating points, with average PSNR
losses below $0.55$ dB, without bitrate-specific
recalibration, paving the way for user-adaptive
green JPEG AI decoding.
\end{abstract}

\section{Problem statement: Sparse and green JPEG AI decoding}
\textbf{Related work on complexity reduction in JPEG AI.}
Early image compression methods based on autoencoder networks \cite{balle,theis,minnen} significantly improved compression performance compared with the JPEG 2000 standard (Wavelet Transform). The new JPEG AI standard adopts neural network-based image compression, incorporating advanced architectures such as Transformers \cite{Transformer}, \cite{STD}.
The new JPEG AI standard provides efficient image compression \cite{JPEGAI2,JPEGAI}
but involves substantial computational complexity at the decoder,
which may limit its deployment on resource-constrained devices,
such as smartphones and embedded systems.
The computational complexity of transformer attention modules (TAMs)
remains a major issue in learned image compression.
The decoder performs matrix products in Transformer Attention Modules (TAMs).
For each attention head, let
\[
\mQ,\mK,\mV\in\mathbb{R}^{c\times n},
\qquad n=d w,
\]
where $c$ denotes the number of channels per attention head
and $d$ and $w$ are the spatial dimensions of the feature maps.
The dense attention mechanism can be expressed as
\begin{equation}
\label{eq:dense_attention}
\mA=\operatorname{softmax}_{\mathrm{row}}
\left(\tau \mQ\mK^{\top}\right),
\qquad
\mY=\mA\mV,
\end{equation}
where $\tau$ is the head-specific learned temperature
parameter of the pretrained JPEG AI decoder, which
remains unchanged in our framework.
$\mQ$ and $\mK$ denote the normalized query and key matrices.
The computational complexity of the two matrix products is
\begin{equation}
\label{eq:dense_complexity}
c_{\mathrm{dense}}
=
\underbrace{c^2n}_{\mQ\mK^{\top}}
+
\underbrace{c^2n}_{\mA\mV}
=
2c^2n.
\end{equation}

Restormer \cite{Zamir2022} introduced transposed
attention across channels, yielding linear
complexity with respect to spatial resolution.
 Pan et al.
\cite{Pan2023} proposed a low-complexity synthesis
transform based on simplified attention and
upsampling modules.
Wang et al. \cite{Wang2024} introduced
Conv-Attention to further reduce decoding complexity.

\textbf{Background on sparsity-inducing projection}
$\ell_1$ projection-based approaches directly enforce sparsity by projecting weight
vectors onto norm balls, typically the $\ell_1$ ball, using efficient algorithms
\cite{duchi,condat}.
While such methods enjoy linear-time complexity, they do not
naturally induce structured sparsity.
Since many modern hardware architectures implement multiply-accumulate operations (MACCs) as a single
instruction, such irregular sparsity patterns fail to translate into practical speed-ups and are poorly suited for efficient parallel execution.\\
Mixed norms provide a principled framework for
enforcing matrix structured sparsity.
In particular, the $\ell_{1,\infty}$ norm promotes
column-wise sparsity by combining an $\ell_\infty$
norm within each column with an $\ell_1$ norm
across columns.
%However, computing the exact Euclidean projection
%onto the $\ell_{1,\infty}$ ball remains challenging
%for large matrices.
Bejar et al \cite{bejar2021fastest} proposed the proximity operator of the dual norm, which is equivalent to the projection by the Moreau identity \cite{Moreau,bau17}. The complexity is 
of order $\mathcal{O}(nm\log(nm))$ for matrices
in $\mathbb{R}^{n\times m}$. These algorithms were improved using a Newton method in \cite{chu}.
The projection on $\ell_{1,\infty}$ ball proposed by Sra~\cite{Sra} relies on an iterative root-finding procedure with bisection-type methods, with a computational
complexity of $\mathcal{O}(mn\log(1/\varepsilon))$.
More recently, Perez et al.~\cite{ICTAI}
introduced a projection on the $\ell_{1,\infty}$ ball that
uses heaps instead of sorting, with a worst-case complexity of
$\mathcal{O}(nm\log(nm))$.

\textbf{Contribution of this paper}
We propose a training-free, decoder-side
sparsification framework operating on the
pretrained JPEG AI Transformer Attention Modules
(TAMs).  
The four main contributions of this paper are:
\begin{itemize}

\item \textbf{Unified variational framework:}
Two convex optimization formulations for
structured sparsification, combining adaptive
$\ell_1$-projected thresholds with closed-form
radial and element-wise clipping solutions.

\item \textbf{Factorized radial clipping:}
Exact factorized implementation preserving the
rank-one structure of spatial contributions,
without explicitly constructing the contribution
matrix.

\item \textbf{Rescaling:}
Mixed-norm preservation with a uniformly bounded
Frobenius approximation error.

\item \textbf{Dual-stage user-adaptive decoding:}
Complementary reduction of the computational
cost of the query--key and attention--value
products, without retraining or modifying the
encoded bitstream.

\end{itemize}

\section{Spatial Sparsification of the Query and Key
Matrices Using Factorized Mixed-Norm Radial Clipping}
\label{sec:spatial_MNC}
Throughout Sections~\ref{sec:spatial_MNC} and~\ref{sec:attention_sparse},
$P_p^\eta$ denotes the Euclidean projection onto the
$\ell_p$ ball of radius $\eta$. 
The vectors $\mathbf{v}$ and $\widehat{\mathbf{u}}$ denote
local aggregation and projected threshold vectors,
respectively, and are distinct from the value matrix $\mV$.\\
%We introduce a factorized radial clipping
%framework for the  $\ell_{1,\infty}$ mixed norm.
Let $\mathbf{q}_j$ and $\mathbf{k}_j$ denote the
$j$-th columns of $\mathbf{Q}$ and $\mathbf{K}$,
respectively. The query--key matrix product can be
decomposed as
\begin{equation}
\mathbf{Q}\mathbf{K}^{\top}
=
\sum_{j=1}^{n}\mathbf{q}_j\mathbf{k}_j^{\top},
\qquad
\mathbf{q}_j,\mathbf{k}_j\in\mathbb{R}^{c}.
\end{equation}

Let $Z\in\mathbb{R}^{c^2\times n}$ denote the
matrix of vectorized rank-one spatial contributions,
with columns
\[
\mathbf{z}_j
=\operatorname{vec}
(\mathbf{q}_j\mathbf{k}_j^\top),
\qquad j=1,\ldots,n.
\]
Define the spatial relevance score using
the $\ell_\infty$ norm:
\begin{equation}
v_j
=\|\mathbf{z}_j\|_\infty
=\|\mathbf{q}_j\|_\infty
 \|\mathbf{k}_j\|_\infty.
\end{equation}
This rank-one identity allows the spatial relevance
scores to be computed without explicitly
constructing the contribution matrix $Z$.\\
Define the mixed norm
\[
\|Z\|_{1,\infty}
=\sum_{j=1}^{n}\|\mathbf{z}_j\|_\infty
=\|\mathbf{v}\|_1.
\]
Let $\rho_s\in(0,1]$ denote the relative spatial
projection radius. The corresponding absolute
radius is defined as
\[
\eta_s=\rho_s\|\mathbf{v}\|_1
      =\rho_s\|Z\|_{1,\infty}.
\]

\textbf{Variational formulation of radial clipping.}
Given a fixed nonnegative threshold vector
$\widehat{u}$, we formulate spatial radial
clipping as the following convex optimization
problem:
\begin{equation}
\label{eq:radial_variational}
\boxed{
\begin{aligned}
\min_{\widetilde{Z}\in\mathbb{R}^{c^2\times n}}
\quad \frac{1}{2}\|\widetilde{Z}-Z\|_F^2
\text{s.t.}\quad
\|\widetilde{z}_j\|_\infty
\leq \widehat{u}_j,\\
\widetilde{z}_j=\alpha_j z_j,
0\leq\alpha_j\leq 1,\quad \forall j.
\end{aligned}
}
\end{equation}

The radial constraint preserves the direction
of each spatial contribution and hence its
rank-one structure whenever $\alpha_j>0$.

In the proposed F-MNC framework, The optimal thresholds in the norm domain are
obtained by Euclidean projection onto the
$\ell_1$ ball:
\begin{equation}
\label{eq:spatial_projection}
\widehat{u}
=P_1^{\eta_s}(v)
\end{equation}

Since the $\ell_1$ projection guarantees
$0\leq\widehat{u}_j\leq v_j$, the unique
minimizer of Eq.~\eqref{eq:radial_variational}
is explicitly obtained by radial clipping:
\begin{equation}
\label{eq:radial_clipping}
\widetilde{z}_j=
\begin{cases}
\dfrac{\widehat{u}_j}{v_j}z_j,
& v_j>\widehat{u}_j,\\[4pt]
z_j, & v_j\leq\widehat{u}_j.
\end{cases}
\end{equation}

Exploiting the rank-one structure of the spatial
contributions, this solution admits an exact
factorized implementation:
\begin{equation}
\boxed{
\widetilde{q}_j
=\sqrt{\frac{\widehat{u}_j}{v_j}}q_j,
\qquad
\widetilde{k}_j
=\sqrt{\frac{\widehat{u}_j}{v_j}}k_j.
}
\end{equation}
for $v_j>\widehat{u}_j$, with both vectors
left unchanged otherwise.
This factorization reduces both computational
and memory complexities from $O(c^2n)$ to $O(cn)$.\\
The active spatial support $I$ is directly
determined by the nonzero entries of the
$\ell_1$ projection of radius $\eta_s$
\cite{duchi,condat}.
Let $m=|I|$ denote its cardinality.
The compacted query and key matrices satisfy
$\widetilde{Q}_I,\widetilde{K}_I
\in\mathbb{R}^{c\times m}$.

\textbf{Rescaling and Frobenius approximation error}
To compensate for the amplitude reduction induced
by radial clipping, we introduce the following analytical
rescaling factor. 
Since 
$\|\widetilde Z\|_{1,\infty}
=\rho_s\|Z\|_{1,\infty},
$
the proposed rescaling factor preserves the mixed norm
of the rank-one spatial contributions and is computed
in $O(1)$ time.
\begin{equation}
\gamma_s=\frac{1}{\rho_s}.
\end{equation}
Using the norm inequality
$\|\mathbf{z}_j\|_2
\leq c\|\mathbf{z}_j\|_\infty$, 
and the identities
$
\|Z-\widetilde Z\|_{1,\infty}
=(1-\rho_s)\|Z\|_{1,\infty}
$, the Frobenius approximation error after
rescaling satisfies
\begin{equation}
\left\|
QK^\top-
\frac{1}{\rho_s}
\widetilde Q_I\widetilde K_I^\top
\right\|_F
\leq
2c(1-\rho_s)\|Z\|_{1,\infty}.
\end{equation}
The bound vanishes at $\rho_s=1$ and remains
uniformly bounded as $\rho_s\to 0$.

\section{Attention sparsification using MNC  }
\label{sec:attention_sparse}
Following spatial sparsification and rescaling,
the attention matrix is computed as
\begin{equation}
A_r=\mathrm{softmax}_{\mathrm{row}}
\left(
\frac{\tau}{\rho_s}
\widetilde Q_I\widetilde K_I^\top
\right).
\end{equation}
We define the attention relevance scores as
\[
v_j^{(a)} = \|(\mathbf{A}_r)_{:,j}\|_\infty,
\qquad j=1,\ldots,c.
\]
Let $\rho_a \in (0,1]$ denote the relative attention
projection radius. The corresponding absolute radius is
\[
\eta_a = \rho_a \|\mathbf{v}^{(a)}\|_1
       = \rho_a \|\mathbf{A}_r\|_{1,\infty}.
\]
Given a fixed nonnegative threshold vector
$\widehat{u}^{(a)}$, we formulate attention
clipping as the following convex optimization
problem:
\begin{equation}
\boxed{
\begin{aligned}
\min_{\widetilde{A}\in\mathbb{R}^{c\times c}}
&\quad \frac{1}{2}\|\widetilde{A}-A_r\|_F^2 \\
\text{s.t.}
&\quad \|\widetilde{A}_{:,j}\|_\infty
\leq \hat{u}_j^{(a)},
\quad \forall j\in\{1,\dots,c\}.
\end{aligned}
}
\label{eq:single_level_attention}
\end{equation}
In the proposed MNC framework, the optimal thresholds in the norm domain are
obtained by Euclidean projection onto the
$\ell_1$ ball:

\begin{equation}
\widehat{\mathbf{u}}^{(a)}
= P_1^{\eta_a}(\mathbf{v}^{(a)}).
\end{equation}
Since $A_r$ is nonnegative by construction, the unique minimizer of the above convex
optimization problem is explicitly obtained
by element-wise clipping:

\begin{equation}
\widetilde A_{ij}
= \operatorname{min}
\left((A_r)_{ij},\widehat u_j^{(a)}\right).
\end{equation}

Since $0\leq\widehat{u}_j^{(a)}\leq v_j^{(a)}$,
element-wise clipping yields
\[
\|\widetilde{A}_{:,j}\|_\infty
=\widehat{u}_j^{(a)}.
\]

The active attention column support $J$ is
directly determined by the nonzero entries of
the $\ell_1$ projection of radius $\eta_a$.
Let $l=|J|$ denote its cardinality.
The compacted attention and value matrices satisfy
$\widetilde{A}_{:,J}\in\mathbb{R}^{c\times l}$
and $V_{J,:}\in\mathbb{R}^{l\times n}$.

%This formulation characterizes clipping exactly as
%a Euclidean projection onto a convex set defined by
%the fixed thresholds $\hat{u}_j^{(a)}$, rather than
%as a Euclidean projection onto the mixed
%$\ell_{1,\infty}$-norm ball itself.\\
Let $P$ denote the exact Euclidean projection of
$A_r$ onto the $\ell_{1,\infty}$-norm ball of
radius $\eta_a$, and let $u^P$ and
$\widehat{u}^{(a)}$ denote the corresponding
optimal and MNC clipping thresholds, respectively.\\
Since scalar clipping is $1$-Lipschitz with
respect to its threshold, the Frobenius distance
between the exact projection and MNC satisfies
\begin{equation}
\boxed{
\|P-\widetilde{A}\|_F^2
\leq
c\sum_{j=1}^{c}
|u_j^P-\widehat{u}_j^{(a)}|^2
=
c\|u^P-\widehat{u}^{(a)}\|_2^2.
}
\label{eq:projection_error}
\end{equation}
Consequently, the computational complexity is reduced
from $c^2n$ to $cln$, while preserving the original
output dimensions. Importantly, the active column support is known
before clipping, enabling a fused implementation
of clipping and compaction of the attention matrix.\\
Both sparsification stages share a unified
variational framework based on Frobenius distance
minimization over convex sets defined by
$\ell_1$-projected thresholds.
The spatial stage additionally imposes radial
constraints to preserve the rank-one structure,
whereas the attention stage admits direct
element-wise clipping.
Both problems admit unique closed-form solutions.
Both clipping operators are exact Euclidean
projections onto their respective convex
feasible sets for fixed thresholds, rather
than onto the mixed $\ell_{1,\infty}$ ball itself.

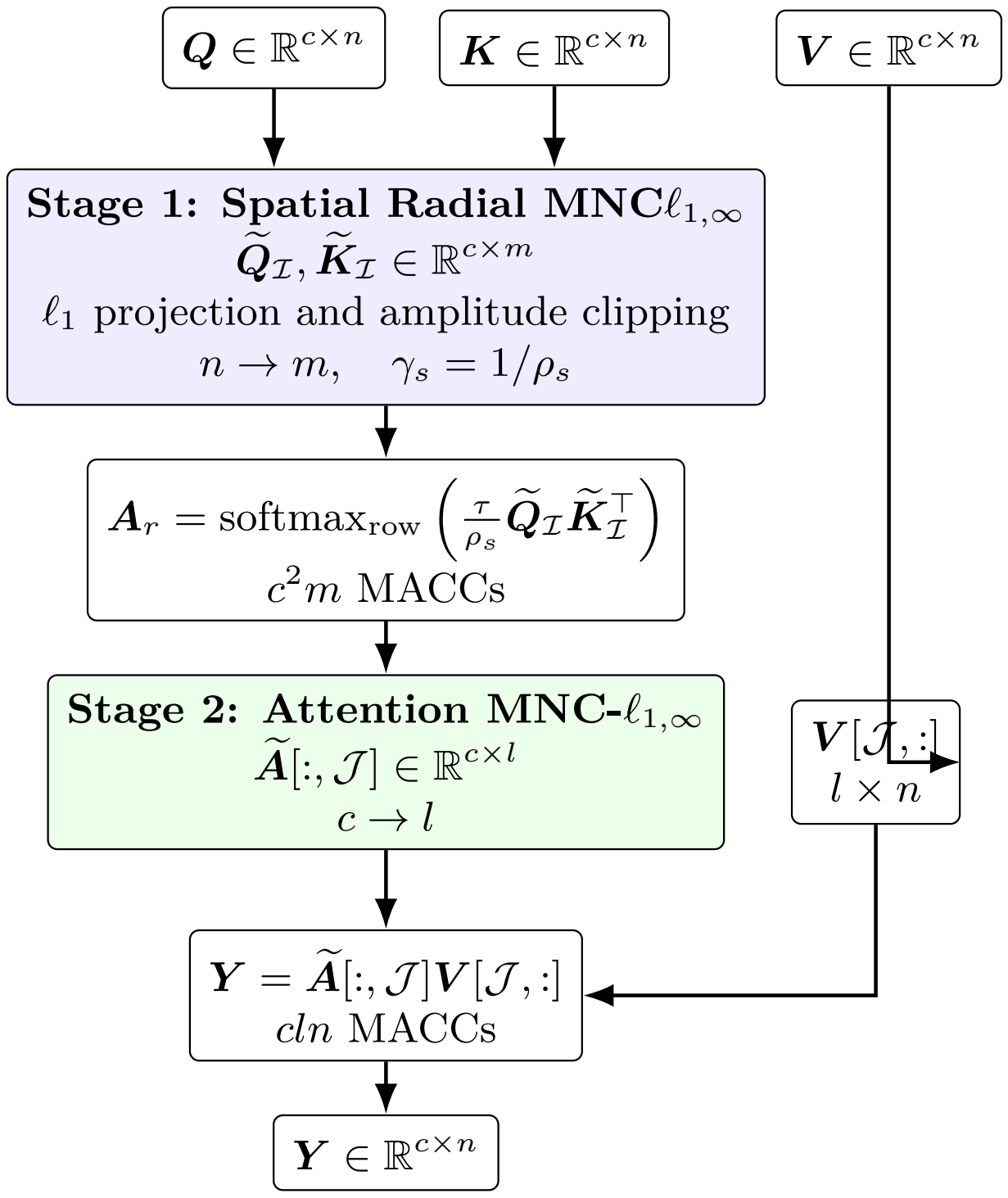
\begin{figure}[t]
\centering
\resizebox{0.95\columnwidth}{!}{%
\begin{tikzpicture}[
    font=\small,
    >=Latex,
    node distance=4mm,
    block/.style={
        draw, rounded corners=2pt,
        align=center,
        inner sep=4pt
    },
    stage/.style={
        block, fill=blue!7,
        minimum width=4cm
    },
    arrow/.style={->,thick}
]

% Input matrices
\node[block] (Q) {$\mQ\in\mathbb{R}^{c\times n}$};
\node[block,right=4mm of Q] (K)
    {$\mK\in\mathbb{R}^{c\times n}$};
\node[block,right=8mm of K] (V)
    {$\mV\in\mathbb{R}^{c\times n}$};

% Stage 1
\node[stage,below=6mm of Q.south east,
      anchor=north] (spatial)
    {\textbf{Stage 1: Spatial Radial MNC$\ell_{1,\infty}$ }\\
     $\widetilde{\mQ}_{\mathcal I},\widetilde{\mK}_{\mathcal I}
       \in\mathbb{R}^{c\times m}$\\
     $\ell_1$ projection and amplitude clipping\\
     $n\rightarrow m,\quad \gamma_s=1/\rho_s$};

% Attention matrix
\node[block,below=of spatial] (attention)
    {$\mA_r=\operatorname{softmax}_{\rm row}
       \left(\frac{\tau}{\rho_s}\widetilde{\mQ}_{\mathcal I}\widetilde{\mK}_{\mathcal I}^{\top}\right)$\\
     $c^2m$ MACCs};

% Stage 2
\node[stage,below=of attention,
      fill=green!8] (projection)
    {\textbf{Stage 2: Attention MNC-$\ell_{1,\infty}$ }\\
     $\widetilde{\mA}[:,\mathcal J]
       \in\mathbb{R}^{c\times l}$\\
     $c\rightarrow l$};

% Compact value matrix
\node[block,right=5mm of projection] (value)
    {$\mV[\mathcal J,:]$\\
     $l\times n$};

% Compact matrix multiplication
\node[block,below=6mm of projection] (product)
    {$\mY=\widetilde{\mA}[:,\mathcal J]\mV[\mathcal J,:]$\\
     $cln$ MACCs};

% Output
\node[block,below=of product] (output)
    {$\mY\in\mathbb{R}^{c\times n}$};

% Connections
\draw[arrow] (Q.south) -- (Q.south |- spatial.north);
\draw[arrow] (K.south) -- (K.south |- spatial.north);
\draw[arrow] (spatial) -- (attention);
\draw[arrow] (attention) -- (projection);
\draw[arrow] (V.south) |- (value.east);
\draw[arrow] (projection) -- (product);
\draw[arrow] (value.south) |- (product.east);
\draw[arrow] (product) -- (output);

\end{tikzpicture}
}

\caption{Dual-stage structured sparsification
of pretrained JPEG AI attention modules.
Spatial MNC-Clipping reduces the query--key
product, while MNC reduces the
attention--value product.}   
\label{fig:dual_stage}
\end{figure}

Figure~\ref{fig:dual_stage} illustrates the
complementary of the two sparsification stages.
Spatial MNC-Clipping reduces the spatial dimension from
$n$ to $m$, while MNC reduces the number
of active attention columns from $c$ to $l$.

\section{Experimental evaluation }
\label{sec:complexity}
\textbf{Speedup using compact matrices}
The computational cost of the two dense attention
matrix products is $c_{\mathrm{dense}}=2c^2n.$ Let $
s_{\mathrm{sp}}=1-\frac{m}{n},
\quad
s_c=1-\frac{l}{c}$
denote the spatial and column-wise structured
sparsities, respectively.
The theoretical speedups of the query--key and
attention--value products are respectively
$G_{QK^\top}=(1-s_{\mathrm{sp}})^{-1}$ and
$G_{AV}=(1-s_c)^{-1}$, yielding a combined speedup
\begin{equation}
\label{speedup}
\boxed{
G_{\mathrm{combined}}
=\frac{2}{2-s_{\mathrm{sp}}-s_c}.
}
\end{equation}
The resulting structured MACCs reduction is
\begin{equation}
r_{\mathrm{structured}}
=1-\frac{c^2m+cln}{2c^2n}
=\boxed{\frac{s_{\mathrm{sp}}+s_c}{2}}.
\label{eq:structured_reduction}
\end{equation}
This expression highlights the complementary nature
of the two structured sparsification stages.
A key property of MNC clipping is its ability
to generate entirely zero attention columns,
enabling computational savings through compact
dense matrix multiplications without requiring
specialized sparse operators.
The reported MACCs reduction accounts for the two matrix products.
The aggregated structured MACCs reduction across
all attention heads h and decoder layers is given by
\begin{equation}
\boxed{
r_{\mathrm{structured}}^{\mathrm{global}}
=
1-
\frac{
\sum_h(c_h^2m_h+c_hl_hn_h)
}{
2\sum_h c_h^2n_h
}.
}
\end{equation}

Experiments were conducted on an Apple M3 CPU
using randomly generated matrices with
$c \in \{32,64,128\}$ and
$n \in \{1024,4096,16384\}$.
The reported speedups are median values over the
9 matrix dimension configurations. 

\begin{figure}[ht]
\centering
\includegraphics[width=.95\linewidth]{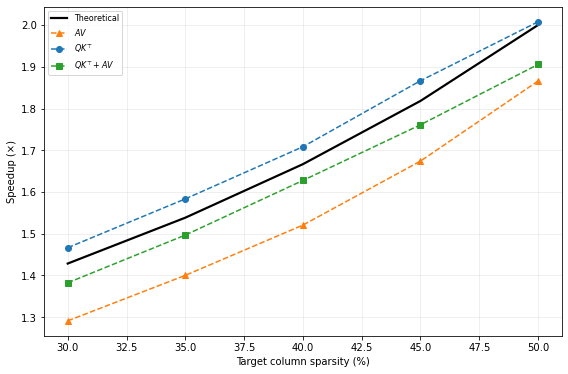}
\caption{Speedup }
\label{Speedup}
\end{figure}
Since PyTorch relies on highly optimized matrix
multiplication libraries and achieves speedups comparable
to those of our native C++ implementation using Apple
Accelerate, we report only the PyTorch results for
clarity and portability across CPU and GPU architectures.
Figure~\ref{Speedup} illustrates the computational
speedup achieved by compact matrix multiplication using
PyTorch.
The experimental speedups closely follow the theoretical
predictions, particularly for the spatial product $QK^\top$.
At $50\%$ column sparsity, the combined speedup reaches
$1.95\times$, compared with the theoretical value of
$2\times$.
These results demonstrate that standard optimized PyTorch
matrix multiplication routines can efficiently exploit
the structured sparsity induced by MNC on precompacted
matrices.\\
\textbf{Experimental evaluation using the JPEG AI HOP Reference Software}
The proposed framework is evaluated using the JPEG AI HOP Reference Software\footnote{%
\url{https://jpeg.org/jpegai/software.html}}.
All images are encoded using the original dense JPEG AI
encoder at fixed operating points.
 Since the performance of the proposed dual-stage sparsification
framework depends on both the spatial projection radius $\rho_s$
and the attention projection radius $\rho_a$, we report the
Pareto frontier~\cite{Deb2001} defined as the set of points that achieve the optimal trade-off
between MACCs savings and quality degradation.
As a PSNR loss of $0.6$~dB on RGB images may have
limited perceptual impact, we benchmark our dual-stage
method against structured pruning \cite{structured}
under the illustrative quality constraint
$\Delta\mathrm{PSNR}\geq -0.6~\mathrm{dB}$.
For each method, the optimal spatial and attention
radii are calibrated by solving:
\begin{equation}
\boxed{
(\rho_s^*,\rho_a^*) =
\underset{
\substack{
(\rho_s,\rho_a)\in\mathcal G\\
\overline{\Delta\mathrm{PSNR}}_{\mathrm{cal}}
(\rho_s,\rho_a)\geq\delta
}
}{\arg\max}
\overline R_{\mathrm{cal}}(\rho_s,\rho_a)
}
\end{equation}
where $\mathcal G$ denotes the set of candidate
radius pairs, $\overline R_{\mathrm{cal}}$
is the average structured MACC reduction,
and $\delta=-0.6$~dB.
The selected radii are subsequently fixed
and applied to the disjoint test dataset
without further hyperparameter optimization.\\
\textbf{Cross-dataset evaluation: Flickr calibration and Kodak  testing }
The calibration dataset consists of 24 randomly
selected Flickr images from a dataset of 473 images.
A single central crop of size $768\times512$
is extracted from each image to match the spatial
resolution of the Kodak images.
The 24 Kodak images were exclusively used
for testing.
For a fair comparison, we adapt the structured pruning
approach of Wen et al.~\cite{structured} to inference
by directly pruning spatial query--key contributions
and attention columns in the pretrained JPEG AI decoder,
without retraining or modifying the encoded bitstream.
\begin{figure}[ht]
\centering
\includegraphics[width=.9\linewidth]{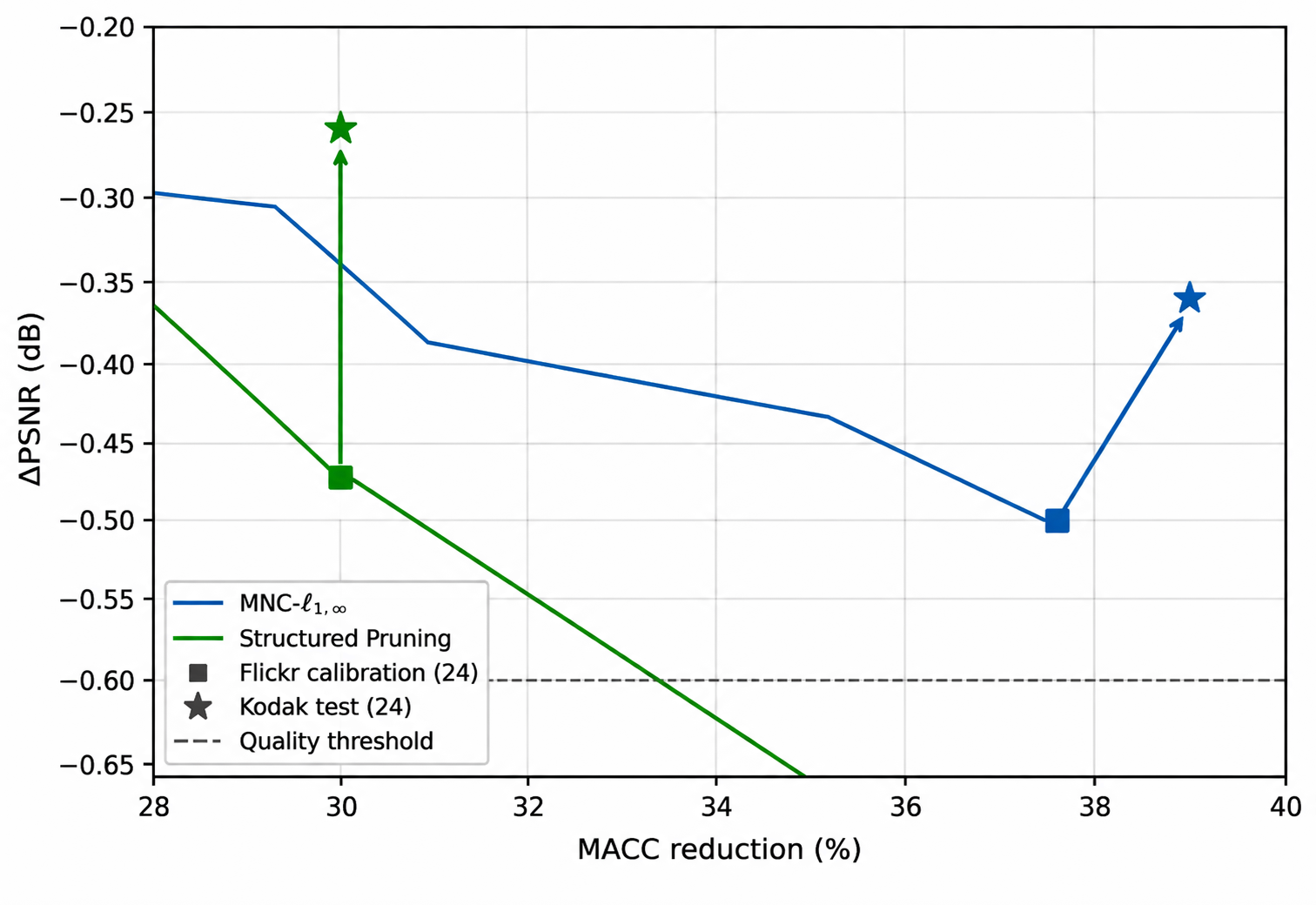}
\caption{Pareto Frontier. Calibration on Flickr images and test on 24 Kodak images : Reconstruction quality versus structured
attention MACCs reduction for Dual-stage MNC 
 vs Dual-stage Pruning}
\label{Pareto-Flickr}
\end{figure}
Figure \ref{Pareto-Flickr} shows that MNC-$\ell_{1,\infty}$ dominates along the Pareto frontier  structured
pruning on the Flickr calibration dataset.
On the Kodak test dataset, MNC achieves an additional
MACC reduction of 9 percentage points at the cost
of only 0.10~dB in PSNR.
%while satisfying the average
%$-0.6$~dB quality constraint without recalibration.
%The optimal normalized radii selected during calibration on the 24 Flickr images are $(\rho_s,\rho_a)=(0.2,0.8)$ for  MNC-$\ell_{1,2}$, and $(0.4,0.9$
%for structured pruning.\\

\begin{figure}[ht]
\centering
\includegraphics[width=.98\linewidth]{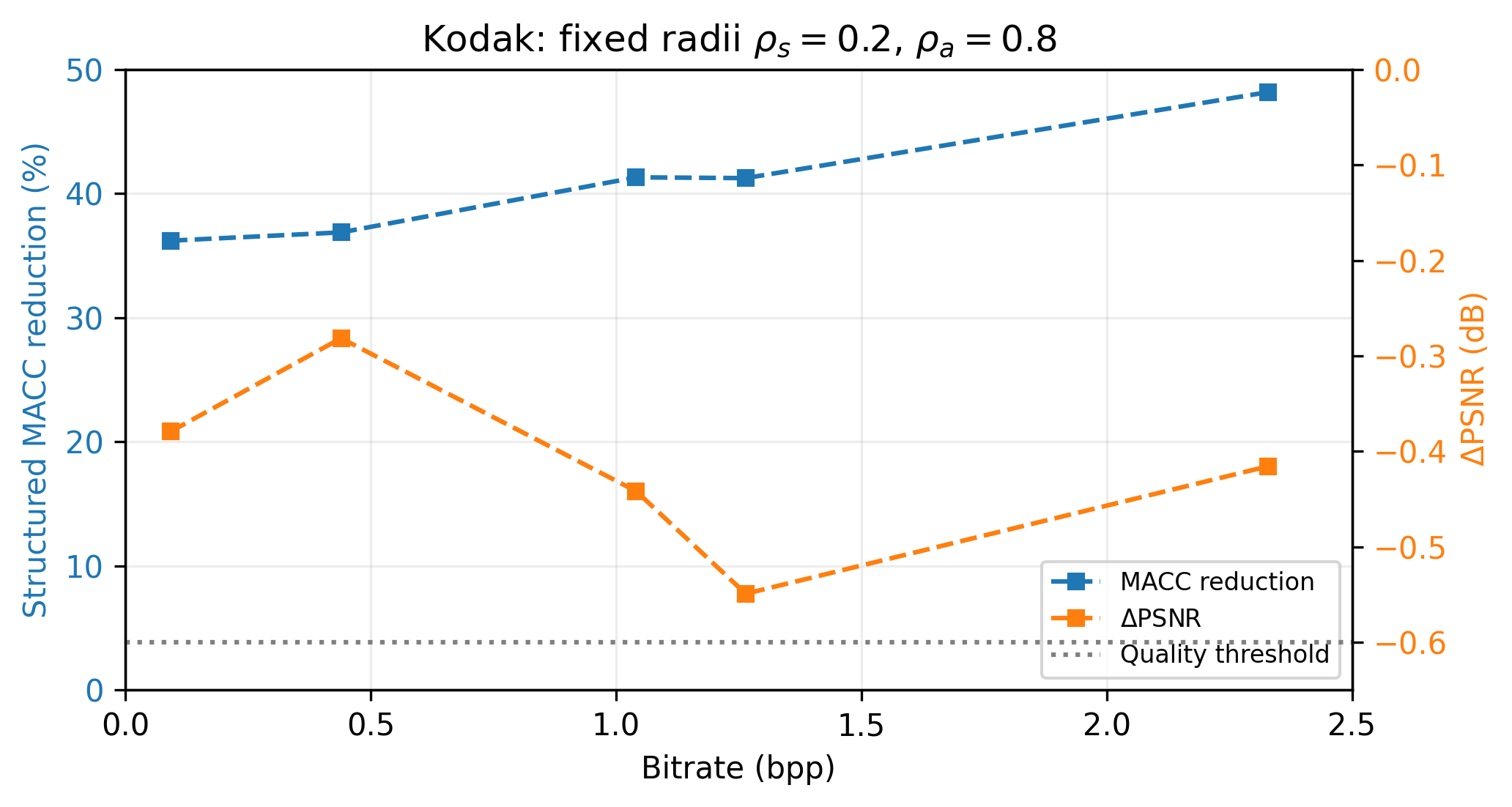}
\caption{Generalization across the five pretrained
JPEG AI operating points on Kodak using fixed
projection radii calibrated on Flickr.
Structured MACC reduction and PSNR degradation
are reported as functions of the bitrate.}
\label{Pareto-Bitrate}
\end{figure}

\textbf{Generalization capability across different
bitrate operating points.}
We evaluate our Dual-stage MNC 
method on the five pretrained JPEG AI configurations,
while keeping the sparsification radii fixed to the values
previously calibrated on Flickr at operating point~2.
Figure~\ref{Pareto-Bitrate} reports the average MACC
reduction and the corresponding PSNR degradation
relative to the dense decoder at each operating point.

We use the same projection radii calibrated at JPEG AI operating point 2.
Across the five pretrained JPEG AI operating
points, covering bitrates ranging from $0.092$
to $2.328$ bpp, the proposed dual-stage
sparsification framework maintains reconstruction
quality close to that of the dense decoder,
with average PSNR losses below $0.55$ dB,
despite substantial structured MACC reductions
ranging from $36.21\%$ to $48.18\%$,
without retraining or bitrate-specific
recalibration.

\section{Conclusion}
We introduced a unified variational framework
for dual-stage structured sparsification of
pretrained JPEG AI decoders.
Both sparsification stages are characterized
as exact Euclidean projections onto convex
sets defined by adaptive $\ell_1$-projected
thresholds, yielding closed-form radial and
element-wise clipping solutions.
The radial formulation further enables an
exact factorized implementation preserving
the rank-one structure of spatial contributions.\\
The proposed framework paves the way for
user-adaptive, energy-efficient JPEG AI decoding,
enabling end users to adjust the trade-off between
reconstruction quality and computational complexity
according to their requirements and available
hardware resources.
It involves an initial calibration step on a
representative set of images, followed by
low-complexity decoding, without retraining
the network or modifying the encoded bitstream.
This flexibility makes the proposed framework
particularly attractive for resource-constrained devices.
Future work will focus on evaluating energy consumption across different
hardware architectures.

\bibliography{references}
\bibliographystyle{plain}

\end{document}

%% file: math_commands.tex
\usepackage{amsmath,amsfonts, bm}

\def\eqref#1{equation~\ref{#1}}
\def\1{\bm{1}}

\def\mA{{\bm{A}}}

\def\mK{{\bm{K}}}

\def\mQ{{\bm{Q}}}

\def\mV{{\bm{V}}}

\def\mY{{\bm{Y}}}

\DeclareMathAlphabet{\mathsfit}{\encodingdefault}{\sfdefault}{m}{sl}
\SetMathAlphabet{\mathsfit}{bold}{\encodingdefault}{\sfdefault}{bx}{n}